\documentclass[11pt,a4paper]{article}
\usepackage{xcolor}
\usepackage[a4paper,top=2cm,bottom=2.5cm,left=2.5cm,right=2.5cm]{geometry}
\usepackage{enumitem,graphicx,tcolorbox}
\tcbuselibrary{skins,breakable}
\usepackage[T1]{fontenc}
\usepackage{mathptmx}
\usepackage[scaled=0.92]{helvet}

\usepackage{amsmath,amssymb,microtype}
\usepackage{booktabs,array,caption,wrapfig}
\usepackage[numbers,sort&compress]{natbib}
\usepackage{float,needspace,placeins,xurl,ragged2e,hyperref}

\definecolor{XPNavy}{HTML}{0D2847}
\definecolor{XPSlate}{HTML}{3D5A7A}
\definecolor{XPInk}{HTML}{0A1830}
\definecolor{XPMist}{HTML}{FBFDFF}
\definecolor{XPLine}{HTML}{E5EBF2}
\definecolor{XPLink}{HTML}{1A56A4}
\hypersetup{
  colorlinks=true, linkcolor=XPNavy, citecolor=XPNavy, urlcolor=XPLink,
  pdfborderstyle={/S/U/W 0},
  pdftitle={InScribe: Internalizing Scaffolds through Agentic Reinforcement Learning},
  pdfauthor={Chunyu Sun, Jiahao Zhang, Yuchen Cao, Bowei Zeng, Siyi Li},
  pdfsubject={XPENG Robotics}
}

\setlist{
  font=\normalfont,
  itemsep=0.22em plus 0.05em minus 0.03em,
  topsep=0.42em plus 0.06em minus 0.06em,
  parsep=0pt, partopsep=0pt
}
\newcommand{\colhead}[1]{{\bfseries\color{XPNavy}#1}}


\newcommand{\method}{InScribe}
\newcommand{\student}{\pi_{\theta}}
\newcommand{\teacher}{\pi_{\mathrm{T}}}
\newcommand{\defaultscaffold}{S_0}
\newcommand{\taskhint}{h_x}
\newcommand{\residualpool}{\mathcal{F}_1}
\newcommand{\success}{Y}
\newcommand{\stageoneupdates}{200}
\newcommand{\stagetwoupdates}{100}

\newcommand{\casefont}{\small}
\newtcolorbox{casebox}[2]{
  breakable, enhanced,
  colback=XPMist, colframe=XPLine, boxrule=0.55pt, arc=2pt,
  borderline west={1.15pt}{0pt}{XPSlate!85},
  left=7pt, right=7pt, top=5pt, bottom=5pt,
  before skip=8pt, after skip=8pt,
  fontupper=\casefont\raggedright,
  parbox=false,
  before upper={\setlength{\parindent}{0pt}\setlength{\parskip}{2.65pt}{\normalsize\bfseries\color{XPInk}#1}\par
    {\color{XPSlate}#2}\par
    \vspace{2pt}{\color{XPLine}\hrule}\vspace{3pt}}
}

\newcommand{\equalmark}{\textsuperscript{\textasteriskcentered}}
\newcommand{\corrmark}{\textsuperscript{\textdagger}}
\newcommand{\xpengmail}[1]{\href{mailto:#1@xiaopeng.com}{#1}}
\title{InScribe: Internalizing Scaffolds\\through Agentic Reinforcement Learning}
\author{Chunyu Sun\equalmark\quad Jiahao Zhang\equalmark\quad
  Yuchen Cao\quad Bowei Zeng\quad Siyi Li\corrmark}

\renewenvironment{abstract}{
  \par\vspace{1.15em}
  {\rmfamily\bfseries\fontsize{10.6pt}{12pt}\selectfont\color{XPInk}Abstract\par}
  \vspace{0.62em}
  \noindent\ignorespaces
}{\unskip\par\vspace{0.2em}}

\begin{document}

\makeatletter
\begingroup
\renewcommand{\@makefntext}[1]{\noindent#1}
\footnotetext[0]{\rule{0pt}{10pt}\color{XPSlate}\equalmark\,Equal contribution\qquad
  \corrmark\,Corresponding author}
\endgroup

\begingroup
\setlength{\parskip}{1pt}
\begin{tcolorbox}[
  enhanced,breakable,colback=XPMist,colframe=XPLine,boxrule=0.22pt,
  borderline north={0.9pt}{0pt}{XPNavy},arc=2pt,outer arc=2pt,
  left=26pt,right=26pt,top=17pt,bottom=18pt,before skip=2pt,after skip=11pt
]
{\includegraphics[height=6.9mm]{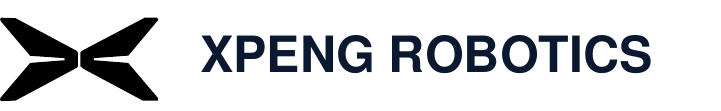}\par}
\vspace{0.62em}
{\rmfamily\bfseries\fontsize{16.2pt}{19.4pt}\selectfont\color{XPInk}\@title\par}
\vspace{0.52em}
{\rmfamily\fontsize{11pt}{13pt}\selectfont\color{XPInk}\@author\par}
\vspace{0.7em}
{\sffamily\small\bfseries\color{XPSlate}XPENG Robotics\\[2pt]
  {\normalfont\ttfamily\fontsize{9.8pt}{11pt}\selectfont
   \hypersetup{urlcolor=XPInk}\color{XPInk}\{\xpengmail{suncy5},\xpengmail{zhangjh37},\xpengmail{caoyc},\xpengmail{zengbw1},\xpengmail{lisy23}\}@xiaopeng.com}\par}
\rmfamily\fontsize{10.15pt}{12.75pt}\selectfont\color{black}
\vspace{-1pt}
\begin{abstract}
Reinforcement learning with verifiable rewards trains coding and terminal
agents from expensive rollouts, yet a task on which every rollout fails yields
no group-relative solver signal and is discarded. Such failures need not mark
the model's limits: with the weights frozen, different harnesses---the programs
that organize the agent's planning, tool use, and verification---recover a
substantial share of them, and a short teacher diagnosis of the failed attempts
recovers more of the remainder. Can these gains outlast the support that made
them possible? We treat harnesses and hints as scaffolds: supports put up during
training and taken down once the policy has learned what they made reachable.
InScribe is a two-stage on-policy RL recipe for internalizing the benefits of
both. In Stage~I the policy writes its own harness before each task, so that
choosing how to work becomes one of its actions; each harness is used once and
discarded. In Stage~II, training continues on the tasks that a Stage-I probe
leaves unsolved under both the stock harness and sampled rewrites, keeping
harness generation and adding a verifier-informed teacher diagnosis as context
rather than as a prediction target. Main evaluations run under fixed harnesses,
with no generated harness and no teacher hint. A 9B student trained this way
outperforms Stock RL by 7.49 percentage points on
Terminal-Bench 2.0 and 6.74 on SWE-bench Verified. Its scores are 10.1
and 11.0 points above those of its base model, respectively. The gains hold
under harnesses it never trained with and transfer to function-calling and
interactive-agent benchmarks it never saw. Through scaffolded training,
the policy learns to use harnesses more effectively and retains that ability
in its weights.
\end{abstract}
\end{tcolorbox}
\endgroup
\makeatother

\section{Introduction}
\label{sec:introduction}

\begin{wrapfigure}{r}{2.3in}
  \centering
  \includegraphics[width=\linewidth]{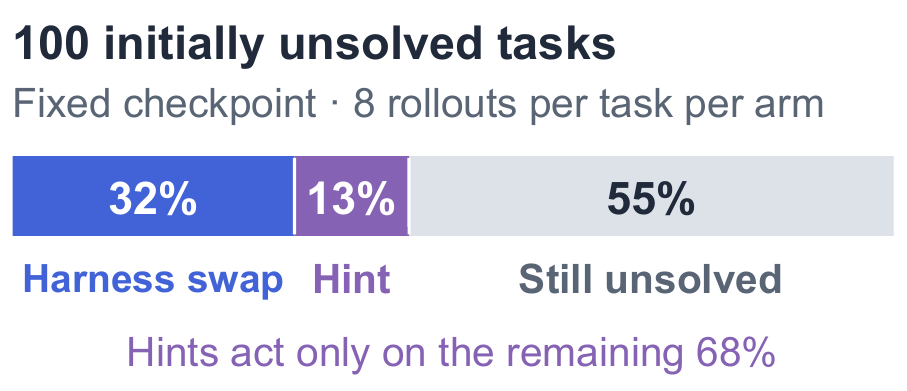}
  \caption{\textbf{Diagnosis on a frozen checkpoint.} Of 100 tasks with no
  success under the stock harness, the two alternative harnesses jointly
  recover 32; a short diagnosis then recovers 13 of the remaining 68
  (Appendix~\ref{sec:e0-motivation}).}
  \label{fig:teaser}
\end{wrapfigure}
Reinforcement learning with verifiable rewards has become the main route to
stronger coding and terminal
agents~\citep{deepseekai2025r1,ivison2026tmax,pan2024swegym,jain2025r2egym}.
The policy attempts a task in an executable environment, a verifier scores the
outcome, and group-relative methods such as GRPO~\citep{shao2024deepseekmath}
turn the variation in scores across a task's rollouts into a learning signal.
Each rollout is costly---an environment, a long sequence of inference and tool
execution---and returns a single scalar. When
every rollout of a task returns zero, the advantages vanish and the whole group
is dropped from the batch~\citep{yu2025dapo,ivison2026tmax}. The environment,
the trajectories, and the verifier runs are spent, and nothing is learned from
them.

Zero reward is not zero information. The failed attempts record what the agent
tried and where it went wrong, and existing work recovers such tasks by
changing something outside the policy, along two lines. One changes how the
agent works: a hand-written harness organizes planning, tool use, verification,
and termination around the model~\citep{merrill2026terminalbench,wang2024openhands},
and harness search rewrites that program around a frozen
model~\citep{hu2024adas,che2026demoevolve}.

The other changes what the agent
knows: memories carry lessons across
episodes~\citep{ouyang2026reasoningbank,zhang2026ace}, and hints guide it
through problems it cannot yet solve~\citep{xia2026hill}. Both make the
supported agent stronger. Improving that agent, however, is a different
objective from improving the policy that remains when the support is withdrawn.

Our position is that harnesses and hints are scaffolds for learning, and
what the policy retains in its weights is the ability to use harnesses
more effectively. A scaffold is put up so that the policy
can reach tasks it otherwise fails, and taken down once it has learned to reach
them. Under this view the
two external fixes become two kinds of training-time support---a way of working
and a piece of information---and the question is no longer how much they help
the agent that has them, but how much of that help the policy retains once they
are withdrawn.

Before further training, we ask how much of the failure is really the model's.
On 100 training tasks with zero verified successes in eight stock-harness
attempts, we hold the weights fixed and vary
first the harness and then the information in context
(Figure~\ref{fig:teaser}; Appendix~\ref{sec:e0-motivation}). Running the same
model under two hand-written harnesses,
Terminus2~\citep{merrill2026terminalbench} and OpenHands
v2~\citep{wang2024openhands}, each with the same eight attempts,
recovers 32 of the tasks between them; a short teacher diagnosis of the failed attempts, placed in context,
recovers 13 of the 68 that remain, under the very harness that had failed them.
The weights never moved, so nearly half of these failures were recoverable
by a change of method or of information. Harness rewrites require no teacher
call; each diagnosis does. We therefore first let the policy change how it
works, then reserve teacher diagnoses for the tasks its probe leaves unsolved.

InScribe turns these observations
into two stages of on-policy RL (Figure~\ref{fig:training-mechanics}).
In Stage~I, harness evolution, the policy learns to rewrite its own harness
specification, within a fixed runtime, before each task, so that choosing how
to work becomes one of its actions. Each rewrite is used once and discarded.
As the policy learns to write harnesses, it also learns to use them more
effectively, for example by interpreting tool feedback to choose its next
action. We use \emph{internalization} for this learned ability when it carries
over to fixed harnesses without generation or teacher hints. Stage~II continues
from the Stage-I checkpoint on the tasks left unsolved by a probe under both
the stock harness and sampled rewrites. Harness generation continues, while
each task is presented with and without a fixed, verifier-informed teacher
diagnosis, used as context rather than as a prediction target.

Our contributions are the recipe and three findings about it.
\begin{itemize}
  \item InScribe, a two-stage on-policy RL recipe that uses harnesses and
        hints as training-time scaffolds; main evaluations use fixed harnesses
        with neither scaffold present
        (Section~\ref{sec:method}).
  \item \textbf{The gains live in the weights.} A 9B student gains 10.12 points
        on Terminal-Bench 2.0 and 11.00 on SWE-bench Verified over its base
        model; the improvement holds under three fixed harnesses, two of them
        never used in training, and transfers to function-calling and
        interactive-agent benchmarks (Sections~\ref{sec:main-results}
        and~\ref{sec:harness-eval}).
  \item \textbf{Harness evolution is worth more than longer training.} Letting
        the policy write its harness beats stock-harness RL with fewer updates,
        and Stage~I learns harnesses that are executable and, by mid-training,
        better than the default (Sections~\ref{sec:ablations}
        and~\ref{sec:analysis-formation}).
  \item \textbf{Diagnoses unlock the all-failure tasks.} Continuing
        RL on the residual tasks without diagnoses leaves the policy where
        Stage~I left it; the same tasks with diagnoses raise it further, and
        this stage is most effective after harness evolution rather than from
        the base model or after stock-harness RL
        (Section~\ref{sec:ablations}).
\end{itemize}
\section{Related Work}

\paragraph{Extracting more from the same rollouts.}
One line keeps the agent fixed and sharpens what its rollouts teach: step-level
credit through implicit step rewards~\citep{liu2026istar}, tree
search~\citep{ji2026treegrpo}, group-in-group advantages~\citep{feng2025gigpo},
or critical-action weighting~\citep{shen2025carl}; failure
attribution~\citep{zhang2026agentracer}; and curricula that order tasks from
easy to hard~\citep{parashar2026e2h}, track the edge of
solvability~\citep{wu2026hive}, or synthesize experience~\citep{chen2026dreamgym}.
These methods improve credit assignment, task selection, or experience
generation. With outcome-only group-relative updates, an all-failure
group provides no reward contrast (Equation~\eqref{eq:all-zero}) and is
commonly filtered out~\citep{yu2025dapo}.

InScribe changes how the agent
attempts the task, making successes appear where the stock harness
yielded none. This moves part of exploration from individual tool actions to
the execution strategy that organizes them. The resulting trajectories still
receive ordinary verifier rewards.

\Needspace{5\baselineskip}
\paragraph{Changing how the agent works.}
Hand-written harnesses fix planning, tool use, verification, and termination
around the
model~\citep{yao2023react,yang2024sweagent,wang2024openhands,merrill2026terminalbench};
agent-program search evolves prompts, workflows, or code around a frozen
one~\citep{hu2024adas,zhou2024symbolic,liu2025sew,che2026demoevolve}.

HASE co-evolves model, harness, and solutions~\citep{luo2026hase} and EvoHarness-RL
learns runtime state management~\citep{ning2026evoharness}. Both evaluate agents with access to the adapted harness, in
program search, classification, or long-horizon interaction.
SEAL is closer to our
position---the model writes self-edits whose only lasting trace is a weight
update~\citep{zweiger2025seal}---but its edits are fine-tuning data and
hyperparameters, not an execution harness inside an RL rollout. In InScribe
the policy writes a task-conditioned harness and executes under it within one
rollout; the harness tokens receive their own outcome credit, unlike retrieved
passages or tool outputs that tool-using RL masks from the
loss~\citep{jin2025searchr1,feng2025retool}, and the harness is discarded when
the rollout ends.

\paragraph{Changing what the agent knows.}
Memory systems carry strategies across episodes through a reasoning
bank~\citep{ouyang2026reasoningbank}, an evolving
context~\citep{zhang2026ace}, or a learned tool-graph
memory~\citep{feng2026searl}, retained at deployment.
EMPO$^2$ combines memory-guided exploration with on- and off-policy
updates to retain gains without memory at test time~\citep{liu2026empo2}.
Training-time guidance takes several forms:
self-proposed interventions~\citep{yang2026int}, augmented
questions~\citep{fang2026piecehint}, minimal sufficient
knowledge~\citep{yu2026knowrl}, the model's own shortened reasoning
traces~\citep{liu2026evocot}, or a co-trained hinter~\citep{xia2026hill}.
LEAP fine-tunes agents on corrections informed by privileged
information~\citep{choudhury2025leap}. NuRL and Scaf-GRPO guide exploration with
hints, QuestA augments questions with partial solutions, and LUFFY incorporates
off-policy demonstrations~\citep{chen2026nurl,zhang2026scafgrpo,li2026questa,yan2025luffy}.
Agent-RLVR trains software-engineering agents on guided reattempts with SFT
and DPO and removes the guidance at evaluation~\citep{da2025agentrlvr}.
InScribe uses on-policy RL, with failures in the update, and confines
diagnoses to the residual pool the Stage-I probe leaves unsolved. The teacher
uses the failed traces and the private training verifier. The clean copies
keep unassisted attempts in the training distribution as the teacher opens
up new successful trajectories.

\paragraph{Agentic RL for software engineering.}
Verifiable executable tasks exist at scale for
repositories~\citep{pan2024swegym,jain2025r2egym,yang2025swesmith} and
terminals~\citep{pi2026nemotronterminal}; RL on them ranges from
software-evolution rewards~\citep{wei2025swerl} to
TMax~\citep{ivison2026tmax}, whose training pool and default harness we adopt.
SWE-bench and Terminal-Bench score success by execution under their own
standard harnesses~\citep{jimenez2024swebench,merrill2026terminalbench}.
\begingroup
\postdisplaypenalty=10000
\section{InScribe}
\label{sec:method}

InScribe trains one policy, $\student$, through two stages of on-policy RL
(Figure~\ref{fig:training-mechanics}). Throughout, an attempt at a task is
made by an \emph{agent configuration} $a=(\student,S,h)$: the policy, the
harness $S$ it runs under, and any guidance $h$ placed in its context. Stage~I
(Section~\ref{sec:stage-one}) lets the policy write $S$: each rollout rewrites
a fixed default harness for its task, executes under the result, and is
credited separately for the rewrite and for the solution. Stage~II
(Section~\ref{sec:stage-two}) also lets a teacher write $h$ for the
tasks that still fail under the stock harness and the harnesses sampled in a
probe. Both scaffolds are removed once training ends: in the main evaluations
the configuration is
$(\student,S_{\mathrm{eval}},\emptyset)$, with $S_{\mathrm{eval}}$ a fixed
benchmark harness, so whatever the two stages taught must be carried by
$\student$ alone.

\begin{figure}[t]
  \centering
  \includegraphics[width=\linewidth]{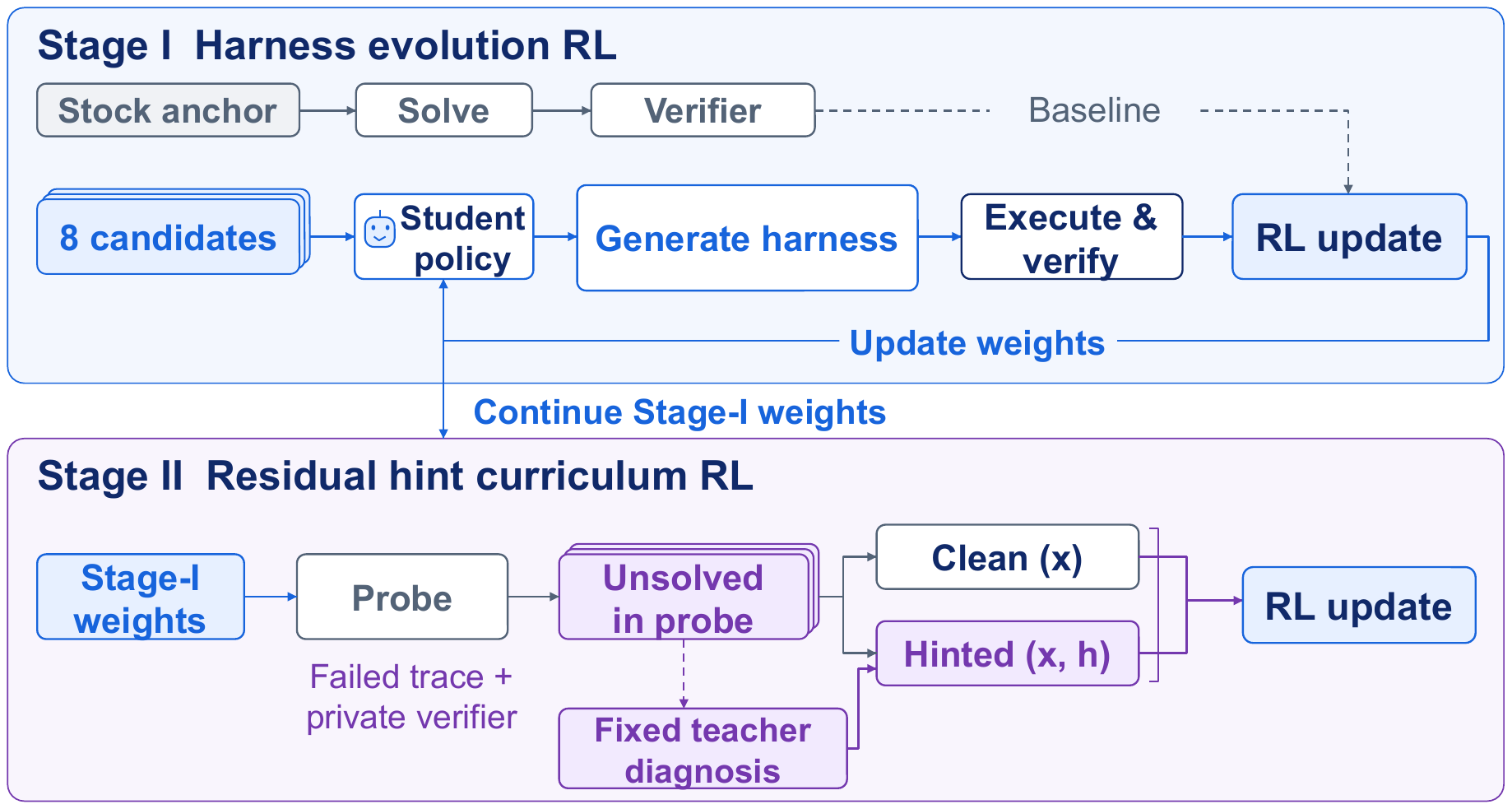}
  \caption{\textbf{Training mechanics.} Stage~I uses one loss-masked stock anchor and
  eight candidates that adapt the fixed default for the current rollout.
  The RL update changes policy weights, not a persistent harness.
  Stage~II uses the 2,500 residual tasks, each present as a clean record
  and as a record with a fixed teacher diagnosis, shuffled 1:1. The teacher
  produces each diagnosis from the student's failed traces and the training
  task's private verifier script.}
  \label{fig:training-mechanics}
\end{figure}

\subsection{Setup and notation}

Tasks $x\sim\mathcal{D}$ live in executable environments. An attempt under
configuration $a$ ends with a verifier verdict $\success(x;a,\xi)\in\{0,1\}$,
where $\xi$ collects sampling and environment randomness. Episodes that fail
for infrastructure reasons---a sandbox that does not start, a verifier that
does not run---are excluded from every reward statistic below; an invalid
attempt is not a zero.

The unit of training is a \emph{cohort}: $G+1$ rollouts of one task under one
policy version, sharing the verifier, environment, sampling temperature, and
token budget. Slot~$0$ runs the stock harness $\defaultscaffold$ and yields the
anchor reward $r_0$; slots $1,\ldots,G$ each run a candidate configuration and
yield rewards $r_1,\ldots,r_G$. Candidates use policy-written harnesses in
both stages, with or without a teacher diagnosis in Stage~II. The cohort
shape and the credit rules of Section~\ref{sec:stage-one} remain unchanged.

Group-relative methods learn from disagreement within the cohort. If every
valid reward is zero, the centered advantages are zero as well,
\begin{equation}
  \sum_{k=1}^{G}r_k=0 \quad\Longrightarrow\quad
  r_k-\frac{1}{G}\sum_{j=1}^{G}r_j=0 \quad\text{for every }k,
  \label{eq:all-zero}
\end{equation}
and the cohort contributes no gradient toward solving the task. Finally, a
task is \emph{recovered} by a change of
configuration if the new configuration yields at least one verified success in
fresh attempts where the old one yielded none; the pilot of
Section~\ref{sec:introduction} and Appendix~\ref{sec:e0-motivation} uses this
term.

\subsection{Stage I: harness evolution}
\label{sec:stage-one}

Three choices realize Stage~I: the harness is a program the policy writes and
then executes under; every cohort carries a stock anchor that did no
rewriting; and writing and solving are credited separately.

\paragraph{The harness as a policy action.}
Each candidate starts from the stock harness $\defaultscaffold$, the TMax
Bash-agent control program~\citep{ivison2026tmax}, which fixes six concerns:
planning, tool use, context retention, verification, recovery, and
termination. Before touching the environment, the policy receives the task,
the stock specification, and its schema, and writes a task-conditioned
replacement $S_i$ as one JSON object covering the same concerns
(Appendix~\ref{app:harness-schema}). It sees no reference solution, verifier
output, or history from other episodes. The runtime validates $S_i$, hashes
it, and loads it; it enforces the tool, loop, and context fields and renders
the remaining fields into the solver's system prompt. The hash fixes the
candidate's status: \textsc{executed} if a valid harness other than
$\defaultscaffold$ ran, \textsc{clone} if the policy returned
$\defaultscaffold$ exactly, \textsc{fallback} if its object failed validation
twice and $\defaultscaffold$ ran instead. The harness is discarded when the
rollout ends; what persists is the policy that wrote it.

\paragraph{The stock anchor.}
Slot~$0$ executes $\defaultscaffold$ and is excluded from the loss: it is the
baseline a rewrite is judged against, not a behavior being trained. We use
$G=8$ candidates, six directed rewrites and two free rewrites,
with the direction the only difference in their prompts; directed slots
spread the rewrites across the concerns, free slots let the policy change what
it judges most relevant, and any slot may return $\defaultscaffold$ when a
change is not warranted.

\Needspace{6\baselineskip}
\paragraph{Credit for writing and for solving.}
The solver channel uses the verifier reward $r_i$. The harness channel scores
an executed rewrite against the stock anchor and penalizes invalid generation:
\begin{equation}
  \delta_i =
  \mathbf{1}\!\left[\mathrm{status}_i=\textsc{executed}\right](r_i - r_0)
  \;-\; \lambda\,\mathbf{1}\!\left[\mathrm{status}_i=\textsc{fallback}\right] ,
  \label{eq:delta}
\end{equation}
so a clone scores $0$, a fallback $-\lambda$, and for $\lambda>0$ an
unparseable harness can never silently buy the default. Candidate $i$'s tokens
split into harness tokens $\mathcal{H}_i$ from the writing turn and solver
tokens $\mathcal{E}_i$ from the solving turns ($\mathcal{H}_0=\emptyset$).
Candidates share the task and verifier across generation prompts and
executed harnesses.
Each channel is centered within the $G$ candidates without variance
normalization~\citep{liu2025drgrpo},
\begin{equation}
  A^{\mathrm{sol}}_i = r_i - \frac{1}{G}\sum_{j=1}^{G} r_j,
  \qquad
  A^{\mathrm{har}}_i = \delta_i - \frac{1}{G}\sum_{j=1}^{G} \delta_j ,
  \label{eq:advantages}
\end{equation}
each token takes its channel's advantage,
$A_{i,t}=\mathbf{1}[t\in\mathcal{E}_i]\,A^{\mathrm{sol}}_i
+\mathbf{1}[t\in\mathcal{H}_i]\,A^{\mathrm{har}}_i$, and enters the PPO
clipped surrogate~\citep{schulman2017ppo} $\ell_{i,t}(A)=\min\{\rho_{i,t}A,\;
\operatorname{clip}(\rho_{i,t},1-\epsilon,1+\epsilon)\,A\}$ with importance
ratio $\rho_{i,t}=\pi_{\theta}(y_{i,t}\mid c_{i,t})/
\pi_{\theta_{\mathrm{old}}}(y_{i,t}\mid c_{i,t})$.
Here $y_{i,t}$ is the sampled token and $c_{i,t}$ its autoregressive context, including the assigned prompt during harness generation and the
executed harness during solving.
The objective
normalizes each channel by its token count and weights the harness channel by
$\beta$,
\begin{equation}
    \mathcal{L}_{\mathrm{I}}(\theta)
    = -\frac{1}{Z_{\mathrm{sol}}}\sum_{i=1}^{G}\sum_{t\in\mathcal{E}_i}
        \ell_{i,t}\!\left(A^{\mathrm{sol}}_i\right)
      -\frac{\beta}{Z_{\mathrm{har}}}\sum_{i=1}^{G}\sum_{t\in\mathcal{H}_i}
        \ell_{i,t}\!\left(A^{\mathrm{har}}_i\right),
  \label{eq:objective}
\end{equation}
with $Z_{\mathrm{sol}}=\sum_i|\mathcal{E}_i|$,
$Z_{\mathrm{har}}=\sum_i|\mathcal{H}_i|$, $\beta=0.1$, and $\lambda=0.05$
(Appendix~\ref{app:training}), so the balance between channels does not depend
on harness length.

\paragraph{Where the split matters.}
When every candidate is \textsc{executed}, centering cancels $r_0$ and
$A^{\mathrm{har}}_i=A^{\mathrm{sol}}_i$
(Appendix~\ref{app:credit-details}); since almost every candidate executes as training progresses (Figure~\ref{fig:stage-one-formation}), the anchor and
penalty act mainly while harnesses are forming and recede afterward. When
every reward is zero, Equation~\eqref{eq:all-zero} empties the solver channel
and only status differences remain: such a cohort teaches the policy to write
valid harnesses and nothing about solving the task. Stage~II is built for
these tasks.

\subsection{Stage II: residual-only teacher hints}
\label{sec:stage-two}

Stage~II changes what the policy trains on, not how it trains. The cohort, the
status labels, and the credit rules of Section~\ref{sec:stage-one} are used
unchanged; what changes is the task set and the context. Three choices realize
the stage: the tasks are only those Stage~I still fails; the guidance is a
fixed diagnosis from a teacher that can see the verifier; and every hinted
task is paired with an unhinted copy of itself.

\paragraph{Selecting residual tasks.}
We freeze the end-of-Stage-I checkpoint $\theta_{\mathrm{I}}$ and probe every
training task with one Stage-I cohort---the stock anchor and eight
harness-writing candidates, no hints---recording the anchor reward
$r_0(x;\theta_{\mathrm{I}})$ and candidate rewards $r_i(x;\theta_{\mathrm{I}})$,
$i=1,\ldots,G$. A task enters the residual pool only if all nine outcomes are
infrastructure-valid and zero,
\begin{equation}
  \residualpool =
  \{\,x\in\mathcal{D}_{\mathrm{train}}:
    r_i(x;\theta_{\mathrm I})=0\ \text{for all }i=0,\ldots,G\,\} .
  \label{eq:all-zero-set}
\end{equation}
These are the tasks that neither the default harness nor any sampled rewrite
solves, so the probe found no solver contrast on them and, since nearly every
candidate now executes, little harness contrast either
(Section~\ref{sec:stage-one}). The probe's failed attempts are kept as
evidence for the teacher (Appendix~\ref{app:residual-selection}). Training
resumes from
$\theta_{\mathrm{II},0}=\theta_{\mathrm{I}}$ with a lower learning rate and
every other setting unchanged (Appendix~\ref{app:training}), and each
candidate again starts from $\defaultscaffold$.

\paragraph{The diagnosis as context.}
For each $x\in\residualpool$ the teacher $\teacher$,
DeepSeek-V4-Flash~\citep{deepseekai2026v4}, receives the task instruction, a
compressed record of the probe's failed attempts, and the private verifier
script for that training task as privileged information
(Appendix~\ref{app:hint-examples}). It returns one short diagnosis
$\taskhint$---a concept-level diagnosis, evidence the student overlooked, a next
direction, and an observable self-check---without executing the task or
seeing a reference solution. The student receives only the diagnosis; the
teacher prompt prohibits verifier-only details, including test paths, test
names, and expected values (Appendix~\ref{app:hint-showcase} gives two
diagnoses verbatim). Each $\taskhint$ is generated once, fixed for the stage,
and placed in the student's context before it writes its harness, so it can
shape the rewrite and the solution alike. It is loss-masked: the policy is
never trained to reproduce it.

\paragraph{Pairing clean and hinted records.}
Every residual task contributes two records, a clean one $(x,\emptyset)$ and a
hinted one $(x,\taskhint)$, identical in task, image, verifier, tools, and
limits; the records are shuffled in a 1:1 mixture with no other replay.
Hinted records guide exploration; clean records train the same policy to solve
the task without that guidance.
Transfer runs through the shared weights: a success under
$\taskhint$ updates the same policy that the clean record of $x$ then tests
without $\taskhint$, and the clean cohort has nonzero solver advantages
only when its candidate rewards differ. This is why the
diagnosis can stay context rather than become a target---what the policy keeps
is not the text of the hint but the behavior that earned reward with it. Each
record forms its own cohort of one stock anchor and eight candidates, with
advantages centered inside that cohort and never across the clean and hinted
arms. Writing $a\in\{\mathrm{clean},\mathrm{hinted}\}$ with
$h_{\mathrm{clean}}=\emptyset$ and $h_{\mathrm{hinted}}=\taskhint$, the
curriculum and objective are
\begin{equation}
  \mu_{\mathrm{II}}
  = \tfrac{1}{2}\,\mathcal{D}_{\residualpool}^{\mathrm{clean}}
  + \tfrac{1}{2}\,\mathcal{D}_{\residualpool}^{\mathrm{hinted}} ,
  \qquad
  \mathcal{L}_{\mathrm{II}}(\theta)
  = \mathbb{E}_{(x,h_a)\sim\mu_{\mathrm{II}}}
    \left[\mathcal{L}_{\mathrm{I}}(\theta; x,h_a)\right],
\end{equation}
with Equations~\eqref{eq:delta}--\eqref{eq:objective} applied within
each cohort. Every verifier-scored candidate in an admitted cohort enters the
update, failures included; only the anchor and the non-policy context are
masked. Stage~II is therefore continued on-policy RL rather than fine-tuning
on filtered successes, and the teacher is called only on the frozen residual
pool. Like the generated harness, the diagnosis is absent at evaluation.
\endgroup
\section{Experiments}

We test the three claims of Section~\ref{sec:introduction} in turn: whether
\method{} improves a 9B student's benchmark performance
(Section~\ref{sec:main-results}), whether these gains transfer across
execution harnesses without generated harnesses or hints
(Section~\ref{sec:harness-eval}), and how harness evolution and diagnostic
guidance contribute to the outcome (Section~\ref{sec:ablations}). Training
diagnostics track executable harness generation and reward over time
(Section~\ref{sec:analysis}).

\subsection{Experimental setup}
\label{sec:exp-setup}

We train
Qwen3.5-9B~\citep{qwen2026qwen35} with TMax's default Bash harness on executable tasks
from the TMax and R2E-Gym-Subset sources~\citep{ivison2026tmax,jain2025r2egym}.
The Stage-I probe admits 2,500 of the 10,000 training tasks to the residual
pool, so Stage~II trains on 5,000 records.
Table~\ref{tab:training-setup} summarizes the two stages; the training pool is
deduplicated against the two primary evaluation benchmarks.
Appendix~\ref{sec:training-system} describes the asynchronous system that makes
nine-rollout cohorts practical.

\begin{table}[!ht]
  \caption{\textbf{Training setup.} Both stages train the same student;
  Stage~II uses fixed, verifier-informed DeepSeek-V4-Flash diagnoses.}
  \label{tab:training-setup}
  \centering
  \normalsize\renewcommand{\arraystretch}{1.41}
  \setlength{\tabcolsep}{5pt}
  \begin{tabular*}{\linewidth}{@{\extracolsep{\fill}}lll@{}}
    \toprule
     & \colhead{Stage I} & \colhead{Stage II} \\
    \midrule
    Initialization & Base Qwen3.5-9B & End-of-Stage-I checkpoint \\
    Tasks & 10,000-task training pool & 2,500 residual tasks from Stage I \\
    Curriculum & Harness adaptation & Clean/hinted records, 1:1; no replay \\
    Updates & \stageoneupdates{} & \stagetwoupdates{} additional \\
    \bottomrule
  \end{tabular*}
\end{table}

Our primary evaluations use Terminal-Bench 2.0 under
Terminus2~\citep{merrill2026terminalbench} and SWE-bench Verified under
OpenHands~\citep{jimenez2024swebench,wang2024openhands}. Broader evaluations
cover terminal tasks, code generation, function calling, and interactive
agents (Appendix~\ref{app:benchmarks}). Evaluation removes generated harnesses and hints. Scores are mean $\pm$ sample
standard deviation over three evaluation runs; reported gaps are differences
between displayed means.

Five control paths isolate continued training, harness adaptation, and
teacher guidance; hint RL below means continued RL with the diagnoses in
context. Stock-harness RL matches the full recipe's 300 updates;
the no-hint continuation matches Stage~II while replacing each diagnosis
with a clean copy. Full control definitions and checkpoint-specific residual
selection appear in Appendix~\ref{app:training}, with the training settings
in Table~\ref{tab:training-settings} and the run footprint in
Table~\ref{tab:footprint}.

\subsection{Main results}
\label{sec:main-results}

Table~\ref{tab:main-results} compares the base model, the released TMax-9B
checkpoint (itself trained from Qwen3.5-9B with the TMax recipe), the Stage-I
checkpoint, and \method{} across ten benchmarks, all under fixed
evaluation harnesses without hints or generated harnesses. All \method{}
entries come from the same Stage-II checkpoint. On the two main benchmarks
\method{} reaches 31.09\% on Terminal-Bench 2.0 and 60.67\% on SWE-bench
Verified, 10.12 and 11.00 points above the base model and 4.87 and 2.20 above
Stage~I.

\begin{table}[!t]
  \caption{\textbf{Agent and code benchmark results.} Mean scores
  (\%, higher is better) over three evaluation runs, reported as
  mean $\pm$ standard deviation. All models are 9B. TB2: Terminal-Bench 2.0;
  SWE-V: SWE-bench Verified; TBLite: OpenThoughts-TBLite; LCB: LiveCodeBench.
  Bold marks the largest mean per column. All \method{} entries use the
  same checkpoint. All entries use fixed evaluation harnesses, with harness generation and teacher hints disabled.}
  \label{tab:main-results}
  \centering
  \normalsize\renewcommand{\arraystretch}{1.16}
  \setlength{\tabcolsep}{4pt}
  \begin{tabular*}{\linewidth}{@{\extracolsep{\fill}}lrrrr@{}}
    \toprule
    \multicolumn{5}{@{}l}{\textbf{(a) Terminal, software engineering, and code generation}} \\
    \colhead{Model / method} & \colhead{TB2} & \colhead{SWE-V} & \colhead{TBLite} & \colhead{LCB-v6} \\
    \midrule
    Qwen3.5-9B & 20.97\,$\pm$\,1.72 & 49.67\,$\pm$\,1.72 & 43.53\,$\pm$\,1.40 & 49.93\,$\pm$\,0.46 \\
    TMax-9B & 22.85\,$\pm$\,1.30 & 54.07\,$\pm$\,0.81 & 57.37\,$\pm$\,1.44 & 50.66\,$\pm$\,0.58 \\
    Stage I & 26.22\,$\pm$\,1.30 & 58.47\,$\pm$\,1.70 & 59.92\,$\pm$\,1.41 & 49.15\,$\pm$\,0.17 \\
    \midrule
    \method{} (Stage II) & \textbf{31.09}\,$\pm$\,1.29 & \textbf{60.67}\,$\pm$\,1.72 & \textbf{62.61}\,$\pm$\,1.42 & \textbf{54.29}\,$\pm$\,1.73 \\
    \bottomrule
  \end{tabular*}

  \par\medskip
  \begin{tabular*}{\linewidth}{@{\extracolsep{\fill}}lrrr@{}}
    \toprule
    \multicolumn{4}{@{}l}{\textbf{(b) Function calling and interactive agents}} \\
    & \multicolumn{3}{c}{BFCL} \\
    \cmidrule(l){2-4}
    \colhead{Model / method} & \colhead{v1} & \colhead{v2} & \colhead{v3} \\
    \midrule
    Qwen3.5-9B & 83.19\,$\pm$\,0.69 & 79.55\,$\pm$\,0.28 & 31.79\,$\pm$\,2.15 \\
    TMax-9B & 81.92\,$\pm$\,0.72 & 78.11\,$\pm$\,0.71 & 51.34\,$\pm$\,0.32 \\
    Stage I & \textbf{83.50}\,$\pm$\,0.48 & 79.09\,$\pm$\,0.49 & 47.96\,$\pm$\,1.73 \\
    \method{} (Stage II) & 82.69\,$\pm$\,0.48 & \textbf{80.41}\,$\pm$\,0.32 & \textbf{53.04}\,$\pm$\,1.40 \\
    \midrule
    & \multicolumn{3}{c}{$\tau^2$-Bench} \\
    \cmidrule(l){2-4}
    \colhead{Model / method} & \colhead{Airline} & \colhead{Retail} & \colhead{Telecom} \\
    \midrule
    Qwen3.5-9B & 46.00\,$\pm$\,2.00 & 44.74\,$\pm$\,2.32 & 81.87\,$\pm$\,0.51 \\
    TMax-9B & 55.33\,$\pm$\,3.05 & 57.02\,$\pm$\,3.04 & 77.49\,$\pm$\,1.83 \\
    Stage I & 52.67\,$\pm$\,3.05 & 53.51\,$\pm$\,1.52 & 79.82\,$\pm$\,1.52 \\
    \method{} (Stage II) & \textbf{68.67}\,$\pm$\,3.05 & \textbf{59.65}\,$\pm$\,3.51 & \textbf{85.20}\,$\pm$\,1.63 \\
    \bottomrule
  \end{tabular*}
\end{table}

\paragraph{Gains across the two stages.}
The two stages leave different footprints. Stage~I lifts the three
terminal and repair benchmarks that resemble its training pool: it exceeds
the released TMax-9B by 3.37 points on Terminal-Bench, 4.40 on SWE-bench
Verified, and 2.55 on TBLite. Stage~I also improves on the base model on BFCL-v3. Stage~II improves
9 of the 10 scores relative to Stage~I. It adds 5.14 points on LiveCodeBench, 5.08 on BFCL-v3,
and 16.00, 6.14, and 5.38 on $\tau^2$-Bench airline, retail, and telecom,
the largest gains in the table, on tasks the recipe never trained on.
These gains extend beyond the training task types without replay.
Across the ten benchmarks \method{} has the highest mean on nine.

\Needspace{6\baselineskip}
\subsection{Does the gain live in the weights?}
\label{sec:harness-eval}

If harness training left its benefit in the generated harness, taking that
harness away would remove the benefit. \emph{Internalization} means the policy learns to use harnesses more
effectively as it learns to write them. Table~\ref{tab:harness-utility}
compares checkpoints under the same fixed harness, without generation or
teacher hints, to test transfer. Generated evaluates each checkpoint with
a harness it writes at inference.

\Needspace{6\baselineskip}
\paragraph{The ordering holds under fixed harnesses.}
Under each fixed harness, the means rise from stock-harness RL to
Stock-started Stage~I to \method{}. Under Terminus2 and OpenHands,
programs it never saw in training, \method{} leads stock-harness RL by 7.49
and 5.62 points. Under Stock, the gains over Stock RL are 1.49 points
for Stage~I and 2.62 for \method{}, with a modest additional gain of 1.13
points from Stage~I to \method{}.

\begin{table}[!ht]
  \caption{\textbf{Policy performance across evaluation harnesses on TB2.}
  Mean scores (\%, higher is better) over three evaluation runs, reported as
  mean $\pm$ standard deviation, as in Table~\ref{tab:main-results}.
  No teacher hints are supplied.
  Stock denotes the fixed default; Generated denotes a rollout-local adaptation
  of it. The Stage I only checkpoint starts from Stock Bash. Dashes mark
  unmeasured settings. Terminus2 scores for the base and released TMax-9B
  checkpoints are from Table~\ref{tab:main-results}. For Stock RL, Stage I only,
  and InScribe, Terminus2 statistics are reused from Table~\ref{tab:stage-ablations}.
  Bold marks the largest mean per column.}
  \label{tab:harness-utility}
  \centering
  \normalsize\renewcommand{\arraystretch}{1.16}
  \setlength{\tabcolsep}{4pt}
  \begin{tabular*}{\linewidth}{@{\extracolsep{\fill}}lrrrr@{}}
    \toprule
    \colhead{Checkpoint} & \colhead{Stock} & \colhead{Generated} & \colhead{Terminus2} & \colhead{OpenHands} \\
    \midrule
    Qwen3.5-9B base & 16.85\,$\pm$\,1.12 & -- & 20.97\,$\pm$\,1.72 & 19.10\,$\pm$\,1.12 \\
    Released TMax-9B & 17.98\,$\pm$\,1.13 & -- & 22.85\,$\pm$\,1.30 & 21.35\,$\pm$\,1.12 \\
    Stage~I, Terminus2 start & 16.85\,$\pm$\,1.12 & -- & 21.35\,$\pm$\,1.12 & 18.35\,$\pm$\,0.65 \\
    Stock-harness RL & 17.23\,$\pm$\,1.30 & 16.10\,$\pm$\,1.29 & 23.60\,$\pm$\,1.13 & 20.22\,$\pm$\,1.13 \\
    Stage I only & 18.72\,$\pm$\,1.72 & 20.22\,$\pm$\,1.13 & 26.22\,$\pm$\,1.30 & 23.79\,$\pm$\,1.18 \\
    \midrule
    \method{} & \textbf{19.85}\,$\pm$\,1.71 & \textbf{23.22}\,$\pm$\,1.30 & \textbf{31.09}\,$\pm$\,1.29 & \textbf{25.84}\,$\pm$\,1.13 \\
    \bottomrule
  \end{tabular*}
\end{table}

We follow TMax in using Stock Bash for its simpler tool protocol and
use fixed Terminus2 on TB2 to test transfer to an interface held out from the
original training. When Stage~I is rerun with Terminus2 as the starting
harness, the Stock-started checkpoint has a higher mean under all three fixed
evaluation harnesses.

Moving from Stock to Terminus2 adds 6.37 points for stock-harness RL, 7.50
for Stage~I, and 11.24 for \method{}. The benefit of a good hand-written
harness grows with harness training rather than shrinking. InScribe
under Stock still scores below the base model under Terminus2.

\paragraph{What can transfer from Stage~I.}
Rewrites change the actions explored during training. In the cron case, the
solver installs the job before exporting and inspecting the crontab. In
the CGo case, it installs the missing development package and preserves the
required build. The solver update reinforces actions in successful
rollouts, and both workflows use actions available in Stock Bash
(Appendix~\ref{app:harness-showcase}). In a separate fixed-Terminus2 pilot,
the solver writes a task-specific check
(Appendix~\ref{app:fixed-harness-case}).

\paragraph{The generated harness is a scaffold, not the product.}
The Generated column measures the policy's own adaptation. For the
stock-harness RL checkpoint, which never practiced writing a harness, running
under its own generated harness costs 1.13 points relative to Stock. Stage~I
turns this into a gain of 1.50, and \method{} widens it to 3.37. The skill of
writing a helpful harness thus grows along the training path. Generated trails Terminus2 and
OpenHands for all three checkpoints with generation scores.

On SWE-bench Verified, enabling generation adds an inference step and
raises the same InScribe checkpoint's mean from 54.47\% under Stock to
57.27\%, a gain of 2.80 points (Table~\ref{tab:followup-components}).

Across three TB2 evaluations, 206 of 267 rollouts changed the harness,
including 137 prompt-only edits and 69 that changed both prompt and runtime.
In the component ablation, prompt-only and runtime-only retain about 45\%
and 11\% of the full Generated harness's gain over Stock, respectively
(Table~\ref{tab:followup-components}).

\Needspace{6\baselineskip}
\setlength{\intextsep}{18pt plus 1pt minus 2pt}
\subsection{What each stage contributes}
\label{sec:ablations}

Table~\ref{tab:stage-ablations} tests whether harness evolution beats longer
stock-harness RL and whether hint RL benefits from it.
Section~\ref{sec:exp-setup} and Appendix~\ref{app:training} define the controls.

\paragraph{Harness evolution beats more of the same training.}
Our stock-harness RL run closely matches released TMax-9B. With 100 fewer
updates, Stage~I improves on this baseline by 2.62 points on TB2 and 4.54
on SWE-V. At the same 300-update budget, \method{} widens these gains to
7.49 and 6.74 points.

\begin{table}[!ht]
  \caption{\textbf{Stage-level ablations.} Evaluation uses fixed benchmark
  harnesses without hints; reporting follows Table~\ref{tab:main-results}.
  C and D are matched Stage-I continuations without and with diagnoses,
  respectively. Training budgets and control definitions are in
  Appendix~\ref{app:training}.}
  \label{tab:stage-ablations}
  \centering
  \normalsize\renewcommand{\arraystretch}{1.44}
  \setlength{\tabcolsep}{4pt}
  \begin{tabular*}{\linewidth}{@{\extracolsep{\fill}}lrr@{}}
    \toprule
    \colhead{Training path} & \colhead{TB2} & \colhead{SWE-V} \\
    \midrule
    Stock RL & 23.60\,$\pm$\,1.13 & 53.93\,$\pm$\,1.30 \\
    Stage I only & 26.22\,$\pm$\,1.30 & 58.47\,$\pm$\,1.70 \\
    \midrule
    Stock RL $\rightarrow$ hint & 24.72\,$\pm$\,1.12 & 53.00\,$\pm$\,1.44 \\
    Base $\rightarrow$ hint & 25.09\,$\pm$\,1.29 & 52.53\,$\pm$\,1.55 \\
        Stage~I $\rightarrow$ no hint (C) & 25.84\,$\pm$\,1.13 & 57.40\,$\pm$\,1.40 \\
    \textbf{Stage~I $\rightarrow$ hint (D, \method{})}
      & \textbf{31.09}\,$\pm$\,1.29 & \textbf{60.67}\,$\pm$\,1.72 \\
    \bottomrule
  \end{tabular*}
\end{table}

\Needspace{8\baselineskip}
\paragraph{Practice without new experience does not help.}
Control C continues from the Stage-I checkpoint on the same record sequence
as D, with every diagnosis removed. One hundred further updates yield
25.84\% and 57.40\%, near Stage~I's 26.22\% and 58.47\%. D, on the same tasks in the same order
with the diagnoses visible, reaches 31.09\% and 60.67\%, 5.25 and 3.27 points
above C; since the two differ only in whether the diagnosis is visible, that
gap is attributable to the diagnoses. The credit rules of Section~\ref{sec:method} predict as much: residual
tasks were selected because every rollout failed at $\theta_{\mathrm{I}}$,
so their clean cohorts are predominantly all-zero and carry little solver
signal, whereas a diagnosis can restore within-cohort contrast when some
candidates succeed and others fail.

\Needspace{5\baselineskip}
\paragraph{Teacher verifier access and distillation.}
We reran Stage~II from the same Stage-I checkpoint with D's setup.
The teacher saw only the task description and failed traces, and the
original verifier still supplied rewards. Without verifier access,
means fell by 0.75 points on TB2 and 1.00 on SWE-V but stayed above C
(Table~\ref{tab:followup-training}).
For on-policy distillation (OPD), Qwen3.5-27B supervises
tokens on the student's own rollouts. InScribe uses diagnoses to guide
exploration and learns from verifier rewards. With the same Stage-I start,
InScribe has higher means than this OPD setup on both benchmarks.
Appendix~\ref{app:followup-signals} gives the comparison scope and
standalone diagnostic-teacher scores.

\begingroup
\setlength{\intextsep}{19pt plus 2pt minus 2pt}
\begin{table}[!ht]
  \caption{\textbf{Stage-II diagnosis and distillation controls.}
  Success rate (\%), mean $\pm$ reported evaluation SD.
  Students run without diagnoses under fixed Terminus2 on TB2 and fixed
  OpenHands on SWE-V. C and D are from Table~\ref{tab:stage-ablations}.}
  \label{tab:followup-training}
  \centering
  \normalsize\renewcommand{\arraystretch}{1.41}
  \begin{tabular*}{\linewidth}{@{\extracolsep{\fill}}lrr@{}}
    \toprule
    \colhead{Stage-II setting} & \colhead{TB2} & \colhead{SWE-V} \\
    \midrule
    No diagnoses (C) & 25.84\,$\pm$\,1.13 & 57.40\,$\pm$\,1.40 \\
    Diagnoses from teacher without verifier access & 30.34\,$\pm$\,1.12 & 59.67\,$\pm$\,0.70 \\
    Diagnoses from teacher with verifier access (D) & 31.09\,$\pm$\,1.29 & 60.67\,$\pm$\,1.72 \\
    On-policy distillation from Qwen3.5-27B & 28.09\,$\pm$\,1.12 & 58.73\,$\pm$\,0.81 \\
    \bottomrule
  \end{tabular*}
\end{table}
\endgroup

\paragraph{Harness evolution is the best first stage among those compared.}
Two paths put hint RL after something other than Stage~I, each probing the
residual pool of its own starting checkpoint. One hundred updates
of hint RL from the base model reach 25.09\% and 52.53\%; hint RL after 200 updates of
stock-harness RL reaches 24.72\% and 53.00\%. Both improve on the base model
but fall 6 to 8 points short of the full recipe on each benchmark. The two
are within a point of each other, with the Stock RL start trailing on TB2
and leading on SWE-V.
Both also trail control C,
so Stage~I without hints already beats hint RL from either other start.
Among the three first stages compared, harness evolution leaves the policy
best placed for the hint stage, which is the order the pilot suggested.

\setlength{\intextsep}{11pt plus 2pt minus 2pt}
\Needspace{6\baselineskip}
\subsection{What Stage I learns to write}
\label{sec:analysis}
\label{sec:analysis-formation}

\begin{figure}[!ht]
  \centering
  \includegraphics[width=1.00\linewidth]{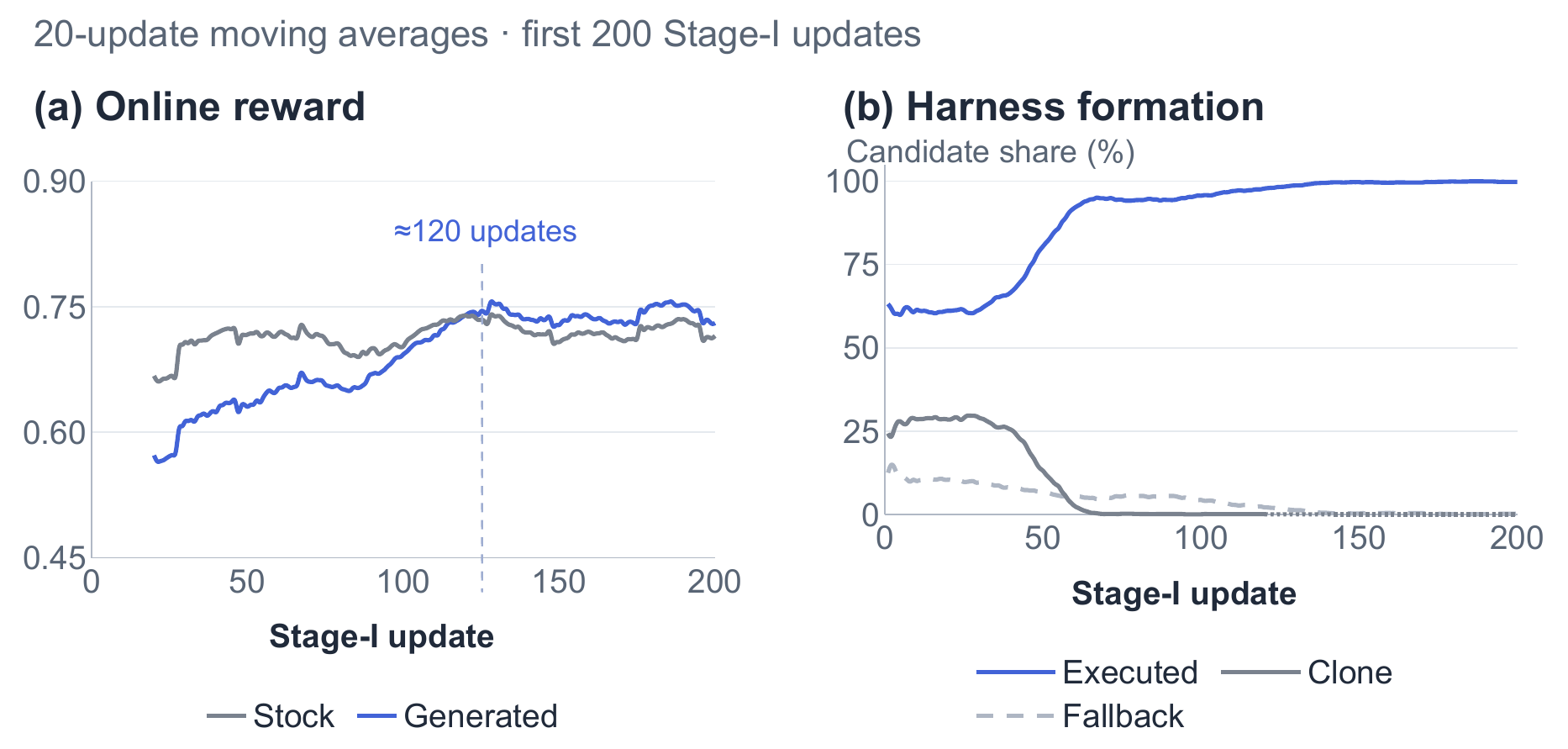}
  \par
  \begin{minipage}{0.90\linewidth}
  \caption{\textbf{Stage-I training dynamics} over the first
  \stageoneupdates{} updates of the training run. (a) Online reward of the
  stock anchor and of the generated-harness candidates. (b) Share of
  candidates that execute a valid non-stock harness, clone the stock harness,
  or fall back.}
  \label{fig:stage-one-formation}
  \end{minipage}
\end{figure}
Figure~\ref{fig:stage-one-formation} separates harness formation from online
utility on the Stage-I training run. Panel (b) shows valid non-stock
execution becoming prevalent during training: early on, a substantial share
of candidates clone the stock harness or fall back after an invalid
generation, and by the second half of the run essentially every candidate
executes a harness that passes the schema, validates, and differs from the
default.

In panel (a), the smoothed reward of generated-harness rollouts overtakes the
stock anchor around update 120 and stays above it for the rest of training. Because the
anchor and the candidates share the task, policy version, and rollout limits
within each cohort, this is evidence that the learned adaptations improve
online reward on the sampled training tasks, not merely that the generated
harnesses are executable.
\FloatBarrier
\section{Conclusion}

This paper asked what should happen to a task an agent keeps failing, and
where whatever it learns from that task should end up. Our answer is that
harnesses and hints are scaffolds for learning rather than the place where
learning should live. \method{} acts on that answer in two stages of on-policy RL:
the policy first learns to rewrite its own harness for each task, and then,
on the tasks that the probe still leaves unsolved, continues with a
fixed teacher diagnosis as context.

The evidence supports the position on three points. A 9B student trained
this way gains 10.12 and 11.00 points over its base model on Terminal-Bench
2.0 and SWE-bench Verified, and the ordering stock-harness RL $<$ Stage~I
$<$ \method{} holds under all three fixed evaluation harnesses, including two
hand-written ones it never trained with. The solving gains persist with harness generation and teacher hints
disabled, consistent with the policy learning to use harnesses more
effectively. The benefit of switching from Stock to Terminus2 grows across
these checkpoints.
Continuing RL on the residual tasks without diagnoses leaves scores near
Stage~I, whereas the same tasks with diagnoses raise them. Hint RL from
the base model or after
stock-harness RL falls 6 to 8 points short of the full recipe, so among the first stages we compared, harness evolution is the one to run
first.

Taken together, the experiments show that what an agent needs in order to
stop failing a task, a way of working or a piece of information, can be
supplied during training and then withdrawn. A longer-range question is
whether what the policy internalizes under today's harnesses survives the
ones that replace them.

\begingroup
\interlinepenalty=10000
\urlstyle{same}
\renewcommand{\bibfont}{\fontsize{10}{11.9}\selectfont}
\setlength{\bibsep}{3.2pt plus .5pt minus .5pt}

\endgroup

\clearpage
\appendix
\setlength{\parskip}{0.26em plus .06em minus .04em}
\section{Frozen-Checkpoint Diagnosis Pilot}
\label{sec:e0-motivation}

The pilot of Section~\ref{sec:introduction} holds the weights fixed and changes
one part of the setup at a time.

\paragraph{Cohort.}
We take the Qwen3.5-9B base model and run it for eight
episodes on every task in the Stage-I training pool under the stock harness. From the tasks with no verified success
in any of the eight episodes we sample 100 at random. Tasks, verifiers, and the model are then frozen for all interventions.

\paragraph{Interventions.}
Each task is run for eight episodes under Terminus2 and eight under OpenHands
v2, with the same model and the same decoding settings as the baseline
(temperature 1.0, top-$p$ 0.95, top-$k$ 20, 262K context, 81,920-token output
cap); Terminus2 uses its JSON terminal protocol and OpenHands v2 its code-tool
interface. A task counts as recovered if at least one episode passes the
verifier. For the tasks that
neither harness recovers, a short diagnostic hint written by
DeepSeek-V4-Flash~\citep{deepseekai2026v4} with the
prompt of Appendix~\ref{app:hint-examples} is placed in the context, and the
task is run again under the stock harness for eight episodes. Every arm therefore has the same episode
budget as the baseline.

\paragraph{Results.}
Table~\ref{tab:e0-motivation} reports task counts. Terminus2 recovers 16
tasks and OpenHands v2 recovers 26, with 10 in common, so 32 of the 100 are
recovered under at least one of the two alternative harnesses, 16 new
attempts per task in total. The hint recovers 13 of the remaining
68 under the very harness that had failed them. Figure~\ref{fig:teaser}
plots the same counts over the 100-task denominator.

\begin{table}[!htbp]
  \caption{\textbf{Frozen-model pilot.} Tasks recovered by each
  intervention out of 100 tasks with no verified success in eight episodes
  under the stock harness. Every arm uses eight episodes per task; the hint is
  applied only to the 68 tasks that neither harness recovers.}
  \label{tab:e0-motivation}
  \centering
  \small\renewcommand{\arraystretch}{1.04}
  \begin{tabular*}{\linewidth}{@{\extracolsep{\fill}}lrr@{}}
    \toprule
    \colhead{Intervention} & \colhead{Recovered} & \colhead{Still failing} \\
    \midrule
    Terminus2 & 16 / 100 & 84 \\
    OpenHands v2 & 26 / 100 & 74 \\
    Either harness & 32 / 100 & 68 \\
    Diagnostic hint, stock harness, on the remaining 68 & 13 / 68 & 55 \\
    \bottomrule
  \end{tabular*}
\end{table}

\paragraph{Stock Bash retries at the same attempt budget.}
Using the frozen checkpoint and the same 100 tasks, we ran 16 fresh Stock
Bash rollouts per task. Four tasks were recovered, each on a single
rollout. The two alternative harnesses recovered 32 distinct tasks using
eight additional attempts each, for the same total attempt budget. The
initial eight Stock attempts selected the cohort.
\section{Experimental Details}

\subsection{Benchmarks and evaluation}
\label{app:benchmarks}
The training pool follows the TMax data and R2E-Gym-Subset
sources~\citep{ivison2026tmax,jain2025r2egym}\footnote{\url{https://huggingface.co/datasets/R2E-Gym/R2E-Gym-Subset}},
with an executable environment and verifier for each task. It is deduplicated
against Terminal-Bench 2.0 and SWE-bench Verified.

Terminal-Bench 2.0 is evaluated under Terminus2, following its official
implementation; SWE-bench Verified is evaluated under
OpenHands 1.6.0~\citep{merrill2026terminalbench,jimenez2024swebench,wang2024openhands}.
The broader suite includes OpenThoughts-TBLite~\citep{raoof2026openthoughtsagent}\footnote{\url{https://huggingface.co/datasets/open-thoughts/OpenThoughts-TBLite}},
LiveCodeBench v6~\citep{jain2024livecodebench}, BFCL
v1--v3~\citep{patil2025bfcl}, and the airline, retail, and telecom domains
of $\tau^2$-Bench~\citep{barres2025tau2}, using an in-house harness that runs
each benchmark's official scoring. Decoding follows the officially
recommended settings for Qwen3.5-9B. The main evaluations repeat each
checkpoint three times per benchmark. Tables report the mean and sample
standard deviation of the three run-level scores in percentage points.
Fixed-harness evaluations use no hints or harness generation. In the
Generated conditions of Tables~\ref{tab:harness-utility}
and~\ref{tab:followup-components}, the policy adapts Stock afresh for
each rollout. Cross-harness comparisons hold the checkpoint and
tasks fixed. All \method{} entries in Table~\ref{tab:main-results} come from
one Stage-II checkpoint.

\paragraph{Fixed interfaces and inference-time generation.}

For the fixed-harness comparison, the Qwen3.5-9B base model and
released TMax-9B are evaluated without harness generation or hints. The
Terminus2 entries for those checkpoints are from
Table~\ref{tab:main-results}. The starting-harness comparison uses the
original Stage-I setup with either Stock Bash or Terminus2 as its initial
harness, then evaluates both checkpoints under the same fixed interfaces
(Table~\ref{tab:harness-utility}).

For the TB2 component comparison, the prompt-only variant retains
the generated solver instructions and uses the Stock runtime. The
runtime-only variant retains the generated execution settings and uses the
Stock solver prompt. The SWE-V comparison uses the same InScribe checkpoint
in both arms and measures the effect of enabling the generation step at
inference. All settings use the benchmark verifier for scoring.

\begin{table}[!htbp]
  \caption{\textbf{Inference-time generation and harness components.}
  Scores are percentages, shown as mean $\pm$ evaluation SD. TB2 Stock and
  Generated are from Table~\ref{tab:harness-utility}. Dashes indicate
  conditions outside the SWE-V comparison.}
  \label{tab:followup-components}
  \centering
  \small\renewcommand{\arraystretch}{1.04}
  \begin{tabular*}{\linewidth}{@{\extracolsep{\fill}}lrr@{}}
    \toprule
    \colhead{Harness} & \colhead{TB2} & \colhead{SWE-V} \\
    \midrule
    Stock & 19.85\,$\pm$\,1.71 & 54.47\,$\pm$\,0.70 \\
    Prompt-only & 21.35\,$\pm$\,1.13 & -- \\
    Runtime-only & 20.22\,$\pm$\,1.13 & -- \\
    Generated & 23.22\,$\pm$\,1.30 & 57.27\,$\pm$\,0.70 \\
    \bottomrule
  \end{tabular*}
\end{table}

\subsection{Training settings and controls}
\label{app:training}
The student is Qwen3.5-9B. Stage~I trains for \stageoneupdates{} optimizer
updates on the 10,000-task pool of Section~\ref{sec:exp-setup}; Stage~II
continues from that checkpoint for \stagetwoupdates{} updates on the residual
records of Appendix~\ref{app:stage-two-data}. Table~\ref{tab:training-settings}
lists the settings. Stage~II lowers the learning rate and leaves every other
setting unchanged. Stock-harness RL uses the same optimizer and batch under the
stock harness for 300 updates. Two details of the two-channel update of
Section~\ref{sec:stage-one}: a cohort is discarded when its harness and solver
masks overlap or either channel is empty, and the learner recomputes
$Z_{\mathrm{sol}}$ and $Z_{\mathrm{har}}$ exactly over each padded batch
rather than approximating them per minibatch.

\begin{table}[ht]
  \caption{\textbf{Training settings for the two stages.}}
  \label{tab:training-settings}
  \centering
  \small\renewcommand{\arraystretch}{1.04}
  \setlength{\tabcolsep}{4pt}
  \begin{tabular}{@{}>{\RaggedRight\arraybackslash}p{0.27\linewidth}>{\RaggedRight\arraybackslash}p{0.47\linewidth}>{\RaggedRight\arraybackslash}p{0.2\linewidth}@{}}
    \toprule
    \colhead{Setting} & \colhead{Stage~I} & \colhead{Stage~II} \\
    \midrule
    Optimizer updates & \stageoneupdates{} & \stagetwoupdates{} \\
    Cohorts per update & 16 & same \\
    Rollouts per cohort & 1 loss-masked stock anchor + 8 candidates & same \\
    Learning rate & $10^{-6}$, constant & $5\times10^{-7}$, constant \\
    Optimizer & Adam ($\beta_1=0.9$, $\beta_2=0.999$, $\epsilon=10^{-8}$), weight decay 0.017 & same \\
    Gradient clipping & 0.3 & same \\
    Policy clipping & $\epsilon=0.15$ below, $0.20$ above & same \\
    KL regularization & none & same \\
    Advantage normalization & centered within the 8 candidates, no variance scaling & same \\
    Reward clipping & 20 & same \\
    Minibatches per update & 1, with recomputed reference log-probabilities & same \\
    Staleness gate & cohorts at most 2 policy versions behind & same \\
    Sampling & temperature 1.0, top-$p$ 1.0, no top-$k$ truncation & same \\
    Context / generation length & 65{,}536 / $\le$16{,}384 tokens per turn & same \\
    Harness specification cap & 8{,}192 estimated tokens & same \\
    Solver turns & 64, plus one harness-writing turn and one repair attempt & same \\
    $\beta$ (harness-channel weight) & 0.1 & same \\
    $\lambda$ (invalid-generation penalty) & 0.05 & same \\
    Hardware & 32 A100 GPUs on 4 nodes & same \\
    \bottomrule
  \end{tabular}
\end{table}

The five control paths are defined as follows:
\begin{itemize}
  \item \textbf{Stock-harness RL:} 300 updates under the stock harness with
  the same optimizer and batch, without harness generation or hints,
  matching the full recipe's total update count.
  \item \textbf{Stock RL $\rightarrow$ hint RL:} 200 stock-RL updates followed
  by 100 hint-RL updates, matching the full two-stage schedule.
  \item \textbf{Base $\rightarrow$ hint RL:} 100 hint-RL updates from the
  base model, without Stage~I.
  \item \textbf{Stage~I only:} the checkpoint before continuation.
  \item \textbf{Stage~I $\rightarrow$ no-hint RL (C):} the same continuation
  as the full recipe (D), replacing each hinted record with its clean copy
  while keeping task identities, order, seed, optimizer, and budget.
\end{itemize}
For Stock RL $\rightarrow$ hint RL and Base $\rightarrow$ hint RL, residual
pools are probed from each path's own starting checkpoint and diagnoses are
regenerated for that checkpoint. Each hint stage therefore trains on the
tasks its own starting policy fails.

\subsection{Run footprint}
Table~\ref{tab:footprint} reports the resources consumed by the two training
stages, read from the run logs: wall-clock time from process start to the
last update of the stage, GPU allocation, sandbox episodes,
and the number of cohorts rolled out against the number the learner accepted.
Sandboxes run on a separate CPU pool, so sandbox-hours and GPU-hours are
concurrent rather than additive.

\begin{table}[ht]
  \caption{\textbf{Run footprint of the two stages.} GPU-hours are the
  32-GPU allocation held for the stage's wall-clock time. A cohort is one
  stock anchor plus eight candidates; the learner consumes 16 accepted cohorts
  per update. Sandbox episodes count every launched episode, including
  retries after failed launches, so they exceed nine per rolled-out cohort.}
  \label{tab:footprint}
  \centering
  \small\renewcommand{\arraystretch}{1.04}
  \setlength{\tabcolsep}{6pt}
  \begin{tabular*}{\linewidth}{@{\extracolsep{\fill}}lrr@{}}
    \toprule
     & \colhead{Stage~I (\stageoneupdates{} updates)} & \colhead{Stage~II (\stagetwoupdates{} updates)} \\
    \midrule
    Wall-clock (h) & 114.5 & 63.5 \\
    GPUs & 32 A100 (24 inference, 8 training) & same \\
    GPU-hours & 3{,}663 & 2{,}032 \\
    Sandbox episodes & 43{,}298 & 20{,}823 \\
    Sandbox-hours & 13{,}538 & 3{,}313 \\
    Cohorts rolled out / accepted & 4{,}768 / 3{,}200 & 2{,}208 / 1{,}600 \\
    \bottomrule
  \end{tabular*}
\end{table}

\paragraph{Evaluation cost.}
Across three joint TB2 and SWE-bench Verified evaluation runs of the
same checkpoint, evaluation used 480 GPU-hours and 1,767 sandbox calls.

\paragraph{Why more cohorts are rolled out than accepted.}
The learner accepts a cohort only if all nine of its rollouts were generated
by the same policy version (Appendix~\ref{app:async}). Rollouts are
long-horizon episodes, a median sandbox lifetime of about seven minutes with a
tail above twenty-five, and an optimizer update completes roughly every 34
minutes in Stage~I, so a cohort whose nine episodes straddle a weight update
is discarded whole rather than mixed across versions. This rule removed
roughly a third of the rolled-out cohorts in Stage~I and just over a quarter
in Stage~II; a smaller number were dropped
by the controller for infrastructure errors or incomplete slots before they
finished. Rejected cohorts never reach the learner and contribute no
gradient; the accepted count is what ``16 cohorts per update'' refers to.

\subsection{Asynchronous training system}
\label{sec:training-system}
\label{app:async}
Generation and optimization run concurrently: an inference pool serves
rollouts while the learner consumes completed cohorts, since a synchronous
barrier would leave the learner waiting on the slowest of nine tool-using
trajectories at every update. One rollout job returns one cohort of $G+1$
rollouts for the same task, and all $G+1$ must come from the same policy
version; a cohort spanning versions is rejected whole, so the comparison
$r_i-r_0$ in Equation~\eqref{eq:delta} is always taken within a single
policy. A staleness gate admits cohorts at most two versions behind the
current policy, and a per-cohort deadline keeps one slow episode from
stalling the queue.

\section{Stage-I Harness Details}

\subsection{Harness specification and runtime mapping}
\label{app:harness-schema}

\paragraph{Specification.}
A harness is one strict JSON object, \texttt{ScaffoldSpecV1}, with nine
top-level components (Table~\ref{tab:harness-schema}). The stock harness
$\defaultscaffold$ is the TMax Bash agent expressed in this format: one
builtin \texttt{bash} tool, a six-phase workflow, full history retention with
a 64-message and 140,000-character window, verification before submission,
diagnose-on-failure recovery, and termination on the completion marker. A
generated harness must contain every component; unknown or missing fields,
duplicate keys, implicit defaults, and out-of-range values are rejected, and
the canonical object is capped at 8,192 estimated tokens. The \texttt{bash}
tool must keep its builtin implementation; any additional tool must ship
Python source that compiles. Two hashes are recorded per candidate: one of the
requested object and one of the object that actually ran.

\begin{table}[H]
  \caption{\textbf{Components of \texttt{ScaffoldSpecV1} and their
  constraints.} Text limits are in characters; enumerations list all admitted
  values.}
  \label{tab:harness-schema}
  \centering
  \fontsize{9.5}{11.4}\selectfont\renewcommand{\arraystretch}{1.14}
  \setlength{\tabcolsep}{4pt}
  \begin{tabular}{@{}>{\RaggedRight\arraybackslash}p{0.19\linewidth}>{\RaggedRight\arraybackslash}p{0.77\linewidth}@{}}
    \toprule
    \colhead{Component} & \colhead{Fields and constraints} \\
    \midrule
    \texttt{v} & constant \texttt{"ScaffoldSpecV1"} \\
    \texttt{prompt} & \texttt{system} ($\le$32{,}000); \texttt{task\_template}
      ($\le$24{,}000, must contain \texttt{\{task\}}); \texttt{planning}
      ($\le$16{,}000) \\
    \texttt{skills} & 1--8 items, each \texttt{name} (lowercase identifier),
      \texttt{trigger} ($\le$4{,}000), \texttt{instructions} ($\le$16{,}000) \\
    \texttt{tools} & 1--8 items, each \texttt{name}, \texttt{description}
      ($\le$4{,}000), a JSON-Schema \texttt{parameters} object, and
      \texttt{implementation}: \texttt{builtin:bash} for the bash tool, or
      Python source ($\le$32{,}000) that must compile \\
    \texttt{loop} & \texttt{phases}: 1--8 items with \texttt{name},
      \texttt{instruction} ($\le$8{,}000), \texttt{exit\_condition}
      ($\le$4{,}000); \texttt{reasoning} $\in$ \{required, optional\};
      \texttt{tool\_policy} $\in$ \{exactly\_one, zero\_or\_one\};
      \texttt{tool\_choice} $\in$ \{required, auto\}; \texttt{tool\_error}
      $\in$ \{surface, diagnose\_then\_retry, replan\}; \texttt{verify\_fail}
      $\in$ \{repair, diagnose\_then\_repair, replan\}; \texttt{no\_progress}
      $\in$ \{inspect, replan, terminate\}; \texttt{observation\_template}
      (contains \texttt{\{observation\}}); \texttt{format\_error\_template}
      (contains \texttt{\{error\}}) \\
    \texttt{context} & \texttt{retention} $\in$ \{full, sliding\_window\};
      \texttt{max\_messages} 2--64; \texttt{max\_chars} 8{,}000--140{,}000;
      \texttt{message\_max\_chars} 1{,}000--24{,}000;
      \texttt{preserve\_initial} (bool) \\
    \texttt{verification} & \texttt{when} $\in$ \{before\_submit,
      after\_changes, every\_phase\}; \texttt{commands}: 1--8 strings
      ($\le$4{,}000 each); \texttt{require\_all} (bool) \\
    \texttt{recovery} & \texttt{strategy} $\in$ \{diagnose, replan,
      rollback\_then\_replan\}; \texttt{diagnostic\_prompt} ($\le$12{,}000) \\
    \texttt{termination} & \texttt{condition} $\in$ \{task\_complete,
      verification\_passed, task\_complete\_and\_verified\}; \texttt{confirm}
      $\in$ \{none, self\_check, one\_extra\_turn\}; \texttt{instruction}
      ($\le$8{,}000) \\
    \bottomrule
  \end{tabular}
\end{table}

\Needspace{5\baselineskip}
\paragraph{What the runtime enforces and what it renders.}
Two kinds of field must be distinguished (Table~\ref{tab:harness-runtime}).
Some fields change the executable behavior of the solver loop: the task
template becomes the user message; the tools become the function schemas the
model may call, with generated Python installed in the sandbox and run by
\texttt{python3} on a JSON argument object under the same time limit as bash;
the tool policy and tool choice are enforced per turn, so a response with the
wrong number of tool calls is returned as a format error; a required-reasoning
policy rejects responses whose text is empty; the context fields set the
history-truncation policy; and a \texttt{one\_extra\_turn} confirmation defers
verification by one turn after the completion marker. The remaining fields are
rendered, by a fixed template, into the solver's system prompt as policy text:
the planning statement, skills, phases and exit conditions, error and
no-progress policies, verification commands, recovery instruction, and
termination condition. They guide the model but are not executed or checked
by the runtime; in particular, verification commands are not run by the
harness, and the system prompt closes with a fixed sentence stating that the
outer kernel still enforces the turn, token, and time limits, the sandbox, the
completion marker, the hidden verifier, and the reward.

\begin{table}[H]
  \caption{\textbf{How each field reaches the runtime.}}
  \label{tab:harness-runtime}
  \centering
  \fontsize{9.5}{11.4}\selectfont\renewcommand{\arraystretch}{1.03}
  \setlength{\tabcolsep}{4pt}
  \begin{tabular}{@{}>{\raggedright\arraybackslash}p{0.43\linewidth}>{\RaggedRight\arraybackslash}p{0.55\linewidth}@{}}
    \toprule
    \colhead{Field} & \colhead{Effect} \\
    \midrule
    \multicolumn{2}{@{}l}{\emph{Enforced by the runtime}} \\
    \texttt{prompt.task\_template} & user message, with \texttt{\{task\}} replaced by the instruction \\
    \texttt{tools} & function schemas offered to the model; generated tools installed and executed in the sandbox \\
    \texttt{loop.tool\_choice}, \texttt{loop.tool\_policy} & request tool-choice setting; number of tool calls per turn checked \\
    \texttt{loop.reasoning} & empty reasoning rejected when \texttt{required} \\
    \texttt{loop.observation\_template},\newline \texttt{loop.format\_error\_template} & rendering of tool output and of format errors \\
    \texttt{context.*} & history truncation: retention mode, message and character limits, initial-message preservation \\
    \texttt{termination.confirm = one\_extra\_turn} & completion marker triggers one further turn before verification \\
    \midrule
    \multicolumn{2}{@{}l}{\emph{Rendered into the system prompt only}} \\
    \texttt{prompt.system}, \texttt{prompt.planning}, \texttt{skills} & instruction text \\
    \texttt{loop.phases}, \texttt{loop.tool\_error}, \texttt{loop.verify\_fail}, \texttt{loop.no\_progress} & workflow and policy text \\
    \texttt{verification.*}, \texttt{recovery.*} & suggested checks and recovery instruction; commands are not executed by the harness \\
    \texttt{termination.condition}, \texttt{termination.instruction}, \texttt{confirm = self\_check} & stopping instruction text \\
    \midrule
    \multicolumn{2}{@{}l}{\emph{Fixed outside the harness}} \\
    & solver turn cap, model context cap, sandbox and network policy, task verifier, completion marker, reward \\
    \bottomrule
  \end{tabular}
\end{table}

\paragraph{Generation turn.}
Before the first environment interaction, each candidate slot receives one
assessment message containing the complete stock specification as JSON, the
list of mutable components, the list of fixed outer-kernel constraints, the
task instruction, and, for the six directed slots, an assigned exploration
direction (planning and decomposition; phase graph and explicit exit
conditions; executable verification and falsification; failure recovery and
replanning; context and evidence retention; termination and loop efficiency).
The direction asks for at least one task-relevant behavioral change on that
axis, forbids decorative edits, and permits returning the exact stock
specification when the axis is irrelevant. The two free slots receive the same
message without a direction. The policy answers with ordinary assistant text
containing exactly one fenced \texttt{json} block; a rejected object is given
one repair attempt with the validator's error. The parsed object is canonicalized,
hashed, and compared with the stock hash: an identical object is a
\textsc{clone}, a valid different object is \textsc{executed}, and an object
that fails validation twice is a \textsc{fallback}, after which the stock
harness runs and the candidate receives the penalty $\lambda$.

\FloatBarrier
\paragraph{Generation prompt.}
The assessment message is assembled from the fixed templates reproduced
below. The stock specification and the JSON schema that the message embeds
are elided here; their content is given in
Tables~\ref{tab:harness-schema} and~\ref{tab:harness-runtime}.

\begin{casebox}{Harness-generation system prompt}
{Verbatim}
\fontsize{10.78}{13.25}\selectfont\ttfamily
\setlength{\parskip}{4pt}
You design the complete task-local solver scaffold.

Return one complete ScaffoldSpecV1 replacement as ordinary assistant text,
inside exactly one fenced `json` block. Do not call a tool and do not
stringify nested objects or arrays. Every required component must be present:
prompt, skills, tools and their executable implementations, agent loop,
context retention, verification, recovery, and termination policy. The fenced
payload must be one strict JSON object: duplicate keys, unknown or missing
fields, implicit defaults, coercion, and value clamping are rejected.

You may reproduce the canonical stock specification exactly; that is audited
as a valid clone. Any non-identical specification is a full replacement. There
is no partial mutation or short decision branch. The canonical artifact limit
is 8192 estimated tokens and artifact cost is zero, so all components and
generated code should be chosen for task performance rather than length
pricing. Generated Python tools read one JSON argument object from stdin and
write their result to stdout. They run with the same task-sandbox identity,
filesystem, network policy, and time limits as builtin bash.

Do not solve the task during this assessment. Do not request archive history,
hidden verifier data, credentials, secrets, cross-episode persistence, or
privileges outside the task sandbox.
\end{casebox}

\begin{casebox}{Harness-generation user message}
{Verbatim skeleton; the embedded stock specification and schema are elided}
\fontsize{10.78}{13.25}\selectfont\ttfamily
\setlength{\parskip}{4pt}
Stock scaffold label: \{label\}

\#\#\# Canonical complete stock ScaffoldSpecV1

[the stock specification as indented JSON]

\#\#\# Strict replacement JSON Schema

[the schema as indented JSON]

\#\#\# Mutable task-local boundary

The replacement owns prompt/task rendering; skills; function schemas and
generated Python implementations; loop phases, reasoning and tool policy;
observation/error formatting; context retention; verification commands;
recovery; and termination policy.

\#\#\# Immutable outer evaluation kernel

- Solver action hard cap: 64

- Model context hard cap: 65536

- Original task/sample and normal /app or /testbed workdir

- Sandbox identity, isolation, filesystem/network policy and timeouts

- Hidden verifier, reward, paired credit, training algorithm and data

- Completion marker recognition and hard token/turn/time termination

- Episode-local scope; no inheritance, promotion, secrets or archive read

\#\#\# Current task

[task instruction]

Assess and configure only; do not solve yet.

\#\#\# Assigned exploration direction \quad [directed slots only]

Primary design axis: \{axis\}.

Make at least one task-relevant behavioral change on this axis when it is
applicable. The change must affect an executable solver behavior; whitespace,
quoting, field order, comments, or pure paraphrase do not count. Preserve
unrelated fields unless changing them is necessary, and do not invent tools
or dependencies merely to satisfy the axis. You may combine the primary axis
with other useful mechanisms. If the axis is genuinely irrelevant to this
task, return the exact canonical stock specification instead of a decorative
change. All original schema, sandbox, and safety constraints remain active.
\end{casebox}

The six axis strings, assigned to the directed slots in this order, are
\emph{planning and decomposition}; \emph{phase graph and explicit exit
conditions}; \emph{executable verification and falsification}; \emph{failure
recovery and replanning}; \emph{context and evidence retention}; and
\emph{termination and loop efficiency}. A rejected object receives one retry
message: ``The full scaffold replacement was rejected: [validator error].
Retry once by returning exactly one fenced json block containing a complete
strict ScaffoldSpecV1 object. Re-send every top-level component, including
prompt.planning, and keep the canonical object within 8192 estimated tokens.
Do not call a tool and do not solve the task yet.''

\Needspace{22\baselineskip}
\subsection{Qualitative examples}
\label{app:harness-showcase}
The three cases below each compare a successful adapted-harness rollout with
a failed stock-harness rollout from the same Stage-I training cohort. The
quoted instructions were generated by the policy and loaded into the solver's
context; they guide execution and do not run tests or enforce correctness.
\begingroup
\renewcommand{\casefont}{\fontsize{10.5}{13.35}\selectfont}
\Needspace{19\baselineskip}
\refstepcounter{subsubsection}\label{app:case-cron}
\begin{casebox}{Case 1. Make completion depend on the final state}
{Network monitoring \hfill Stock: fail \quad Adapted: pass}
\textbf{Task.}
Build a network monitor, configure a five-minute cron schedule, and save
a backup of the configured crontab.

\textbf{Harness adaptation.}
The generic workflow is replaced with task-specific phases:
setup $\rightarrow$ create script $\rightarrow$ execute $\rightarrow$
schedule $\rightarrow$ submit.
The new scheduling phase contains these original instructions:
\begin{quote}
\itshape
\textquotedblleft Configure execution scheduling via cron and save the crontab backup.\textquotedblright

\textquotedblleft The cron job is configured in the user's crontab and backed up.\textquotedblright
\end{quote}
The second sentence is the phase's exit condition. The harness also requests
route-status and connectivity-log checks.

\textbf{Stock execution.}
The student backs up an empty crontab \emph{before} installing the schedule.
The final backup is empty even though the schedule itself is installed.

\textbf{Adapted execution.}
The student installs the schedule first, then exports and inspects the
crontab. The backup contains the five-minute entry. It also performs the
specified route-status and log-length checks and passes the verifier.

\textbf{What this illustrates.}
The harness makes a multi-step completion condition explicit:
back up the \emph{resulting} system state, not its initial state.
\end{casebox}

\Needspace{19\baselineskip}
\refstepcounter{subsubsection}\label{app:case-pipeline}
\begin{casebox}{Case 2. Stage the pipeline and gate submission on assertions}
{Video, metadata, and CI pipeline \hfill Stock: fail \quad Adapted: pass}
\textbf{Task.}
Parse a state-machine event log, extract video frames with ffmpeg only
while the log is in the \textsc{recording} state, write a metadata
sanitiser that passes a clean corpus and rejects an evil one, and wrap both
in a CI script that asserts the pass and fail rates.

\textbf{Harness adaptation.}
The six generic phases become parser $\rightarrow$ video\_extract
$\rightarrow$ sanitiser $\rightarrow$ pipeline $\rightarrow$ assertions
$\rightarrow$ submit, each with a checkable exit condition:
\begin{quote}
\itshape
\textquotedblleft Video extraction script extracts frames during RECORDING state only.\textquotedblright

\textquotedblleft Sanitiser script passes all clean and fails all evil metadata.\textquotedblright
\end{quote}
Verification lists three commands: the sanitiser's PASS count on the clean
corpus, its FAIL count on the evil corpus, and a check that the frames
directory is non-empty. The recovery strategy becomes rollback-then-replan,
the loop policy switches to inspect on no progress and replan on failed
verification, and termination is gated on the assertions:
\emph{\textquotedblleft Only submit when all tests pass.\textquotedblright}

\textbf{Stock execution.}
The log places \textsc{recording} between 5 and 15 seconds, so one frame
per second gives ten frames. The student's extraction script produces
fifteen, its CI script reports the count without comparing it with the log,
and it submits with the wrong frame set and fails.

\textbf{Adapted execution.}
The student writes and tests the log parser first, extracts with an explicit
5-to-15-second window and obtains ten frames, catches a sanitiser that lets
two evil samples through and rewrites it, then runs the CI script and the
three assertions before submitting. It passes in 33 turns.

\textbf{What this illustrates.}
Phase exit conditions turn each component into a deliverable, and the
assertion-gated termination makes submission depend on checks that the
stock rollout never made.
\end{casebox}

\Needspace{19\baselineskip}
\refstepcounter{subsubsection}\label{app:case-cgo}
\begin{casebox}{Case 3. Keep the student on the required build path}
{Go and C log analyzer \hfill Stock: fail \quad Adapted: pass}
\textbf{Task.}
Repair a polyglot log analyzer: initialize the Go module, fix a buffer
overflow in a C parser linked through CGo, fix a data race in the Go
orchestrator, build, run the analyzer on a log, and write the flagged URIs
sorted and deduplicated.

\textbf{Harness adaptation.}
The phases follow the repair: analyze $\rightarrow$ setup\_module
$\rightarrow$ fix\_c\_memory $\rightarrow$ fix\_go\_race $\rightarrow$
build\_success $\rightarrow$ run\_analyzer $\rightarrow$ process\_output
$\rightarrow$ submit. The module phase reads:
\begin{quote}
\itshape
\textquotedblleft Initialize Go module with path `security/loganalyzer',
identify build dependencies, configure CGo linking.\textquotedblright
\end{quote}
and the race phase exits only when \textquotedblleft Data race in concurrent
goroutines fixed.\textquotedblright{} A security-analysis skill directs the
student to read the C and Go code for memory-safety and concurrency issues
before editing. Verification checks that the binary and the sorted output
file exist. This harness was written midway through Stage~I training.

\textbf{Stock execution.}
When CGo fails because the C headers are missing, the student abandons CGo:
it deletes the C sources, rewrites the orchestrator in pure Go, later
recreates a \textquotedblleft fixed\textquotedblright{} parser in a
subdirectory the build does not use, and after 63 turns submits a binary
without the C parser, which fails.

\textbf{Adapted execution.}
Facing the same missing headers, the student inspects the empty include
directory, installs the C development package, keeps the CGo structure,
fixes the overflow and the race, builds, runs the analyzer, and writes the
sorted output. It passes in 36 turns.

\textbf{What this illustrates.}
A phase graph that names the required components keeps the student
repairing the environment instead of removing the component that fails to
build.
\end{casebox}
\endgroup

\Needspace{14\baselineskip}
\subsection{Credit derivation}
\label{app:credit-details}
For either score $s_i\in\{r_i,\delta_i\}$ in
Equation~\eqref{eq:advantages}, subtracting the candidate mean gives
$s_i-\bar{s}=\frac{G-1}{G}(s_i-\bar{s}_{-i})$, where $\bar{s}_{-i}$
averages the other candidates. Under independent rollout draws
conditional on the task, stock anchor, slot assignments, and sampling policy,
this leave-one-out baseline is independent of candidate $i$'s sampled
actions. The prompts and executed harnesses can differ across candidates.

When every candidate is \textsc{executed}, $\delta_i=r_i-r_0$ and the common
stock reward cancels under centering:
\begin{equation}
  A_i^{\mathrm{har}}=(r_i-r_0)-\frac{1}{G}\sum_j(r_j-r_0)
  =r_i-\frac{1}{G}\sum_jr_j=A_i^{\mathrm{sol}}.
\end{equation}
The anchor therefore affects credit only in cohorts with mixed execution
status. When every verifier reward is zero, every solver advantage is zero,
and the raw harness delta is $0$ for executed candidates and clones and
$-\lambda$ for fallbacks. With $k$ fallbacks among $G$ candidates, centering
gives the non-fallback candidates $+\lambda k/G$ and the fallbacks
$-\lambda(G-k)/G$; if all candidates share one status, the harness channel
carries no signal either.

The weight $\beta=0.1$ keeps the short harness channel from dominating an
update whose solver channel carries far more tokens; $\lambda=0.05$ is small
enough that a fallback ranks below a clone without outweighing task deltas.
We did not tune either value.

\subsection{A task-specific check under a fixed harness}
\label{app:fixed-harness-case}

In an exploratory evaluation of a separate Stage-II checkpoint trained with
replay, we used fixed Terminus2 without harness generation or teacher hints.
On the TB2 task \texttt{cancel-async-tasks}, the solver wrote and ran a
Python script to check peak concurrency and cancellation cleanup. The
first checks reported an empty cleanup list. The solver revised the
implementation and the checks, reran the script, and passed the benchmark
verifier. This rollout illustrates tool construction through the existing
terminal interface. How often this occurs across tasks or checkpoints
remains open.

\Needspace{14\baselineskip}
\section{Stage-II Residual Curriculum and Teacher Hints}
\label{app:stage-two-data}

\subsection{Residual task selection}
\label{app:residual-selection}
The residual pool contains 2,500 tasks, not trajectories. Its construction
follows Equation~\eqref{eq:all-zero-set}:
\begin{enumerate}
  \item Freeze the checkpoint obtained after Stage~I.
  \item Run each training task through the Stage-I cohort: six directed and
        two free harness-writing candidates plus one stock anchor, without
        hints.
  \item Admit the task only if all nine rollouts are infrastructure-valid and
        all nine verifier rewards are zero; an infrastructure failure is not a
        zero reward. Keep the failed traces for the teacher.
  \item Freeze the resulting task list before Stage~II begins.
\end{enumerate}

\subsection{Clean and hinted records}
Section~\ref{sec:stage-two} defines the clean and hinted records, their 1:1
mixture, and the per-cohort credit they inherit from Stage~I. The hint itself
is generated once per task by DeepSeek-V4-Flash from the inputs and prompt of
Appendix~\ref{app:hint-examples}. The no-hint control (C) replaces each hinted
record with its clean twin and keeps task identities, order, seed, optimizer,
and budget.
\subsection{Teacher access and prompt}
\label{app:hint-examples}
The two cases at the end of this section come from hint-assisted reattempts
under the Stage-II teacher protocol of Section~\ref{sec:stage-two}: the
teacher sees the task instruction, a compressed failed attempt, and the
private verifier script, and the student receives only the resulting hint.
They illustrate the protocol, not the trained policy's hint-free performance.
The teacher uses one system instruction for terminal and software-engineering
tasks; its opening is reproduced below with line wrapping adjusted.

\Needspace{14\baselineskip}
\begin{casebox}{Teacher system prompt: role and inputs}
{Verbatim excerpt}
\fontsize{9.45}{11.45}\selectfont\ttfamily
You are an expert terminal-task tutor. A student agent (a 9B model working
in a Linux sandbox via bash tool calls) failed a task. You see:

1. the task instruction (the student saw this),

2. a compressed trace of the student's failed attempt (the student produced this),

3. the PRIVATE verifier script that decides pass/fail (the student can NEVER see this).

Produce ONE short hint that helps the student succeed on a FRESH attempt from scratch.
\end{casebox}

\paragraph{Output contract.}
The remaining instructions request concept-level diagnosis, evidence already
visible to the student, a next direction, and an observable self-check.
They prohibit disclosure of verifier-only paths, test names, expected values,
or other hidden specifics, and prohibit ready-made code and exact repair
commands. The hints name source files, faulty conditions, and repair strategies; in a
shuffled sample of 300 hints that we inspected, none disclosed anything
visible only in the verifier.

\begingroup
\raggedright
The requested JSON fields are \texttt{failure\_type}, \texttt{hypothesis},
\texttt{overlooked\_evidence}, \texttt{next\_\allowbreak{}direction},
\texttt{success\_check}, and \texttt{confidence}. Failure type is selected
from localization, planning, implementation, verification, and infrastructure;
confidence is low, medium, or high. The four free-text fields have respective
word/character limits of 40/320, 30/240, 40/320, and 25/200. Both limits apply
to each field.\par\endgroup

\Needspace{23\baselineskip}
\begin{casebox}{Teacher user-message template}
{Template with line wrapping and typography adjusted}
\ttfamily
\footnotesize
\setlength{\topsep}{0pt}
\begin{verbatim}
## Task instruction (visible to student)
{instruction}

## Student failure trace (compressed;
   the student's own attempt)
- finish_reason: {finish_reason}, tool_calls: {num_calls},
  assistant_turns: {n_turns}
- last actions and observations:
{actions}
- final assistant message:
{final_msg}

## PRIVATE verifier script
(hindsight ground truth -- never reveal its internals)
```bash
{verifier}
```

Return the JSON hint now.
\end{verbatim}
\end{casebox}

\paragraph{Input compression and variants.}
The failed attempts from the probe are concatenated into one record; the
compressor then keeps the first 2,500 characters of the task instruction and
at most the final eight assistant actions with their observations. Actions are truncated to their final 800 characters;
observations retain error-biased excerpts of up to 700 characters.
The compressor drops the earliest retained actions until the serialized
failure record fits a 9,000-character budget. The verifier is truncated to
its first 6,000 characters. A no-trace variant supplies the instruction and
verifier without the failed attempt; a no-verifier variant supplies the
instruction and failed attempt without the private script.

\Needspace{24\baselineskip}
\subsection{Hint examples}
\label{app:hint-showcase}

Each case contrasts four unassisted with four hinted reattempts. We quote
the teacher's output and summarize a successful student trajectory.

\begin{casebox}{Hint case 1. Separate aggregation from self-confirmation}
{SQLite validation \hfill No hint: 0/4 \quad Hint: 4/4}
\textbf{Task and initial failure.}
Repair a backup validator that reports each customer's order amount and
item count. The student replaces an implicit cross join with explicit joins,
but summing order amounts after joining items counts each order repeatedly.
Its self-check reuses the same query and reports zero error; the verifier
instead reports a mean absolute error of approximately 820.66.

\textbf{Teacher diagnosis.} \emph{Implementation; high confidence.}

\textbf{Hypothesis.}
\emph{Joining orders to items multiplies each order row by its item count, inflating SUM(o.amount). Amount must be summed over orders alone; only item count needs the items join.}

\textbf{Overlooked evidence.}
\emph{Your self-check reused the same flawed join query, so MAE 0 against itself proves nothing. Customer\_1 amount 306.96 is inflated by fan-out.}

\textbf{Next direction.}
\emph{Restructure: aggregate orders per customer independently from the items count (e.g., separate aggregation or subquery), then combine. Verify one customer's amount by hand against raw orders rows.}

\textbf{Success check.}
\emph{Pick one customer\_id; SUM(amount) straight from orders table must equal your JSON total\_order\_amount for that customer.}

\textbf{Student response.}
The student separately aggregates order amounts and item counts, combines
the results, and independently checks a customer's sum against the orders
table. It passes the verifier. The hint supplies the diagnosis and checking
strategy; the student writes and executes the repair.
\end{casebox}

\Needspace{24\baselineskip}
\begin{casebox}{Hint case 2. Move debugging to the correct layer}
{Pillow image resizing \hfill No hint: 0/4 \quad Hint: 2/4}
\textbf{Task and initial failure.}
Preserve transparent-white pixels when resizing RGBA or LA images with
nearest-neighbor sampling. The failed attempt makes 50 tool calls and
repeatedly edits and rebuilds C sampling code, while the incorrect alpha
conversion occurs earlier in the Python wrapper.

\textbf{Teacher diagnosis.} \emph{Localization; high confidence.}

\textbf{Hypothesis.}
\emph{Bug is in Python, not C: resize converts RGBA/LA to premultiplied RGBa before sampling regardless of filter. NEAREST must skip premultiplication; Geometry.c edits are the wrong layer.}

\textbf{Overlooked evidence.}
\emph{Your uint32 macro hack only patched C sampling; premultiplication happens earlier, in Image.py via convert('RGBa'), before any C code runs.}

\textbf{Next direction.}
\emph{Revert Geometry.c. In src/PIL/Image.py, gate the RGBa premultiply step on resample not being NEAREST, in resize and the sibling transform path. Pure-Python change, no rebuild.}

\textbf{Success check.}
\emph{Issue example's getcolors yields (255,255,255,0) for transparent half, and Pillow's existing resize/transform tests still pass.}
(The expected pixel value is quoted from the issue text in the task
instruction, which the student sees.)

\textbf{Student response.}
The student edits the Python alpha-conversion conditions and checks
the issue reproduction and resize tests. It makes further corrections
before passing the verifier. A similar diagnosis from the no-verifier
variant yields zero successes in four reattempts.
\end{casebox}

\subsection{Training signals and standalone teacher performance}
\label{app:followup-signals}

The OPD and diagnosis-guided RL runs use different teachers and
supervision. DeepSeek-V4-Flash is also evaluated on its own under Terminus2
on TB2 and OpenHands on the full SWE-V set. With thinking disabled, its
scores are 42.70\,$\pm$\,1.12 on TB2 and 67.07\,$\pm$\,0.70 on SWE-V.
With thinking enabled, they are 53.93\,$\pm$\,1.12 and
73.13\,$\pm$\,0.81, respectively. Scores are means with reported evaluation
standard deviations.
\end{document}